\PassOptionsToPackage{unicode}{hyperref}
\PassOptionsToPackage{hyphens}{url}

\documentclass[
  11pt,
]{article}
\usepackage{amsmath,amssymb}
\usepackage{iftex}
\ifPDFTeX
  \usepackage[T1]{fontenc}
  \usepackage[utf8]{inputenc}
  \usepackage{textcomp} 
\else x
  \usepackage{unicode-math} 
  \defaultfontfeatures{Scale=MatchLowercase}
  \defaultfontfeatures[\rmfamily]{Ligatures=TeX,Scale=1}
\fi
\usepackage{lmodern}
\ifPDFTeX\else
\fi

\IfFileExists{upquote.sty}{\usepackage{upquote}}{}
\IfFileExists{microtype.sty}{
  \usepackage[]{microtype}
  \UseMicrotypeSet[protrusion]{basicmath} 
}{}
\makeatletter
\@ifundefined{KOMAClassName}{
  \IfFileExists{parskip.sty}{%
    \usepackage{parskip}
  }{
    \setlength{\parindent}{0pt}
    \setlength{\parskip}{6pt plus 2pt minus 1pt}}
}{
  \KOMAoptions{parskip=half}}
\makeatother
\usepackage{xcolor}
\usepackage[margin=2.5cm]{geometry}
\usepackage{longtable,booktabs,array}
\usepackage{calc} 
\usepackage{etoolbox}
\makeatletter
\patchcmd\longtable{\par}{\if@noskipsec\mbox{}\fi\par}{}{}
\makeatother
\IfFileExists{footnotehyper.sty}{\usepackage{footnotehyper}}{\usepackage{footnote}}
\makesavenoteenv{longtable}
\usepackage{graphicx}
\makeatletter
\def\maxwidth{\ifdim\Gin@nat@width>\linewidth\linewidth\else\Gin@nat@width\fi}
\def\maxheight{\ifdim\Gin@nat@height>\textheight\textheight\else\Gin@nat@height\fi}
\makeatother
\setkeys{Gin}{width=\maxwidth,height=\maxheight,keepaspectratio}
\makeatletter
\def\fps@figure{htbp}
\makeatother
\usepackage[numbers,sort&compress,square]{natbib}
\usepackage{authblk}
\usepackage{amsmath}
\usepackage{newunicodechar}
\newunicodechar{−}{\ensuremath{-}}
\newunicodechar{μ}{\ensuremath{\mu}}
\usepackage{caption}
\author[1]{{\L}ukasz Jele{\'n}}
\author[2]{Alicja Jele{\'n}}
\author[3]{Rafa{\l} Gurgurewicz}
\affil[1]{Faculty of Computer Science and Telecommunications, Wroc{\l}aw University of Science and Technology, Wroc{\l}aw, Poland} 
\affil[2]{Foundation for the Support of Innovation, Research and Development, Wroc{\l}aw, Poland}
\affil[3]{GuruStats, Warszawa, Poland}
\date{}
\ifLuaTeX
  \usepackage{selnolig} 
\fi
\usepackage[]{natbib}
\IfFileExists{bookmark.sty}{\usepackage{bookmark}}{\usepackage{hyperref}}
\IfFileExists{xurl.sty}{\usepackage{xurl}}{} 
\hypersetup{
  pdftitle={Convolution-Based Aggregation of Heat Predictions for Speedway Match Forecasting},
  hidelinks,
  pdfcreator={LaTeX via pandoc}}

\title{Convolution-Based Aggregation of Heat Predictions for Speedway
Match Forecasting}
\date{}

\begin{document}
\maketitle

\begin{abstract}
A speedway match consists of 15 four-rider heats with five main outcomes, and the final score is the sum of heat results. We propose a convolution-based forecasting method that combines calibrated heat-level distributions into a final margin distribution updated after each heat. Heat results are predicted from Elo-based rider ratings, starting gates and heat number with multinomial logistic regression or gradient-boosted trees, and calibrated by temperature scaling. The calibrated heat distributions are convolved into the distribution of the final match margin, from which win, draw and loss probabilities follow. The proposed method was evaluated on 587 matches in the PGE Ekstraliga from 2017 to 2025 in a rolling-origin design, together with a frozen hold-out test on the 2024 and 2025 seasons. The method matches a team rating before the match and lowers the log-loss by 0.024 once the last two heats are nominated, while each in-play update takes less than a millisecond. We also propose a latent match effect with a closed-form Bayesian update that corrects the under-dispersion caused by assuming independent heats, raising the coverage of the nominal 80\% prediction interval from 73\% to 82\%. The approach applies to any outcome that is a sum of predictable discrete subevents.

\end{abstract}

\hypertarget{introduction}{%
\section{Introduction}\label{introduction}}

Many systems produce a cumulative quantity that is the sum of a known
number of discrete, noisy subevents such as the energy of a pulse train,
the number of defects in a batch, or the score of a match. When each
subevent can be forecast individually, the distribution of the aggregate
is obtained by convolution, and the forecast can be updated exactly as
subevents are observed. This paper studies such a compositional
forecasting method in motorcycle speedway, a sport with an unusually
clean structure.

In the PGE Ekstraliga in Poland, the world's strongest speedway league,
a match consists of 15 heats. In each heat, two riders of the home team
meet two riders of the away team over four laps. The riders score 3, 2,
1 and 0 points depending on the finishing position. Apart from rare
exclusions, a heat therefore ends with one of five team results: 5:1,
4:2, 3:3, 2:4 or 1:5. The line-up of heats 1-13 is fixed before the
match, and the riders for heats 14 and 15 are nominated by the team
managers after heat 13. The team with the most points after heat 15 wins
the match, and a draw at 45:45 is also possible.

In the literature, speedway has received little attention in
forecasting. \citet{kaczorek2026} recently predicted individual riders'
points in a heat. Nevertheless, no published model links heat-level
predictions to match-outcome probabilities nor is there a model that
updates these probabilities during a match. These models might be
valuable to broadcasters, team analysts, and anyone interested in live
match estimates.

In this paper, we introduce a forecasting framework for speedway match
prediction. The proposed method uses a discrete convolution, which
combines calibrated heat-level distributions and is updated after each
heat. To evaluate the framework, we use a frozen hold-out set alongside
a rolling-origin setup \citep{tashman2000} on twelve seasons of data.
The performance is demonstrated against both pre-match and in-play
baselines. Additionally, we analyze the limitations of assuming
independent heats by incorporating a latent match effect with a
closed-form Bayesian update, effectively correcting under-dispersion in
the predicted margin distribution.

\hypertarget{related-work}{%
\section{Related Work}\label{related-work}}

The literature review was performed across five main themes. The first
was match-level modeling, which is a widely used outcome model in sport.
In football, independent \citep{maher1982} and dependent
\citep{dixon1997, karlis2003} Poisson models of goals are standard. The
dynamic versions allow team strengths to evolve as state-space processes
\citep{glickman1998, koopman2015}. Furthermore, rating systems such as
Elo \citep{elo1978} and its Bayesian extensions \citep{glickman1999}
summarize strength as one number per competitor and provide effective
baselines without additional complexity \citep{hvattum2010}. With the
development of machine learning, models relying on engineered features
have become increasingly popular \citep{bunker2019, hubacek2019}.
However, a review by \citet{bunker2022} on the application of machine
learning techniques for predicting team sport results noted that
performance gains over simple rating baselines are often small.
Similarly, \citet{strumbelj2010} as well as \citet{wunderlich2018}
reported that bookmaker odds serve as a strong predictive benchmark when
available. However, no consistent historical archive of odds was
accessible for this study.

Another explored area was the composition of match level prediction
based on smaller units. Here, tennis is the best example of this
strategy, where scoring rules are a combination of point by point win
probabilities into a game, set, and match results, automatically
producing live in play predictions \citep{klaassen2003, barnett2005}.
Speedway follows a similar cumulative structure but with simpler
composition rules. It uses a fixed number of heats, each described by a
discrete probability distribution that is added together to produce the
final score. The main difference here is that, in tennis, the
probability of winning a point is usually assumed constant throughout a
match. In speedway, rider pairs change from heat to heat and this
requires a unique probability distribution.

A similar approach is used in in-play forecasting strategy, where a
compositional structure was substituted with a probability function.
This function like a Brownian motion approximation \citep{stern1994}, a
Bayesian model of goalscoring rates \citep{robberechts2021} or a
dynamically updated calibration \citep{kovalchik2019} binds current
score, the time remaining and pre match player strength and determines
an in-play win probability.

The fourth theme addresses model calibration and evaluation, where
forecasting models must be both calibrated and sharp
\citep{gneiting2007b}. Standard post hoc calibration techniques include
Platt, isotonic scaling \citep{niculescu2005} and temperature scaling
\citep{guo2017}. In the Methods section, we describe the proper scoring
rules that are used throughout this study. In speedway, the fifth area
of literature exploration, except for rider point prediction at a heat
level of \citet{kaczorek2026}, the existing speedway literature focuses
mainly on starting gate advantage \citep{williamson2020} and reaction
times \citep{markowski2023}. Both areas demonstrate the heat level
dynamics what gives a strong rationale for the direct application of a
compositional model.

\hypertarget{dataset}{%
\section{Dataset}\label{dataset}}

For the purpose of this study, we used a GuruStats PGE Ekstraliga
statistics for heats from 2014 to 2025 \citep{gurustats}, collected and
maintained by one of the authors. Matches with less than 15 heats or
nonstandard scores were removed leaving 774 matches with a total of
11610 heats. To verify the data, a random sample of 7 matches per
season, for a total of 84 matches was checked against the official match
records published by Speedway Ekstraliga, and no discrepancies were
found. Furthermore, points recorded as letter codes for exclusion, fall,
tape or engine failure were converted to zero. In a typical speedway
match, each can have one of the five results summarized in Table 1. The
3:3 results from two different orders, what explains the most frequent
appearance in the dataset. Additionally, the heat result is expressed as
the home margin \emph{m} = \emph{H} − \emph{A}. Irregular results caused
by exclusions are very rare, only 0.52\% of all heats and therefore they
were mapped to the nearest main class.

\begin{longtable}[]{@{}clcc@{}}
\caption{Heat results, home finishing positions.}\tabularnewline
\toprule\noalign{}
Result & Home positions & Margin \emph{m} & Frequency \\
\midrule\noalign{}
\endfirsthead
\toprule\noalign{}
Result & Home positions & Margin \emph{m} & Frequency \\
\midrule\noalign{}
\endhead
\bottomrule\noalign{}
\endlastfoot
5:1 & 1st and 2nd & +4 & 20.4\% \\
4:2 & 1st and 3rd & +2 & 19.3\% \\
3:3 & 1st and 4th or 2nd and 3rd & 0 & 35.3\% \\
2:4 & 2nd and 4th & −2 & 13.9\% \\
1:5 & 3rd and 4th & −4 & 11.1\% \\
\end{longtable}

To test the proposed framework, we split the dataset to training,
validation and test sets and this split was kept frozen. For training we
have used results from seasons 2014-2022 with 569 matches, season 2023
with 68 matches served as validation and seasons 2024 and 2025
consisting of 137 matches was used for testing. Because 137 matches give
wide confidence intervals, we also run a rolling-origin evaluation
\citep{tashman2000}, where each season \emph{s} from 2017 to 2025 is
predicted by models trained on seasons before \emph{s}, with calibration
based on season \emph{s} − 1. This pipeline allowed us to obtain 587 out
of sample matches.

\hypertarget{methods}{%
\section{Methods}\label{methods}}

In this section, we describe a forecasting framework for speedway
matches that aggregates heat level outcome distributions into overall
match predictions. The proposed approach starts with the calculations of
rider rating and is followed with feature engineering for individual
heats used by the compositional model that is then applied to predict
individual heat results and match outcome.

To determine rider's rating, we have applied an Elo system, which is a
self-correcting rating scheme that updates a competitor's skill rating
\citep{elo1978}. It is based on the difference between their actual
match outcome and their expected probability of winning. In the proposed
framework, the Elo rating is updated after every heat from the four
cross team pairs:

\[E_{ij} = \frac{1}{1 + 10^{\left( R_{j} - R_{i} \right)/400}}, \tag{1}\]

\[R_{i}' = R_{i} + K_{i}\sum_{j}\left( S_{ij} - E_{ij} \right), \tag{2}\]

where \(K_i\) = 40, 30 or 20 for riders with fewer than 75, 75 to 150
and more than 150 career heats \citep{kaczorek2026}. Ratings are frozen
at the start of each match, so a pre-match forecast doesn't use any
information from the current match.

With the updated rider ratings used as a primary input, we built a
heat-level classifier that predicts each heat margin. For a given heat
\(j\), the feature set consist of the sorted ratings for each scheduled
rider of both teams, their starting gates, the mean rating of each team,
rating differences, and the heat number. Because the reserves used
during the match are not known in advance, the algorithm always uses the
scheduled rider. The only exception is when a rider replacement is
declared before the match. Heats 14 and 15 are nominated during the
match and after heat 13, therefore, before that point their features are
replaced by each team's two highest rated riders, which we refer to as
the top 2 proxy. For these heats, a second model without gate features
is used. To estimate the probabilities over the heat outcome classes
\(c \in \{ -4, -2, 0, +2, +4 \}\), a multiclass classifier such as
gradient-boosted trees (XGB) or multinomial logistic regression (LR) is
used \citep{chen2016}. Hyperparameters were fixed in advance to 400
trees of depth 3, learning rate 0.03, and subsampling 0.8. They were not
tuned and the probabilities were calibrated by temperature scaling on
the validation season according to Eq. 3.

\[p_{j}(c) = \frac{\exp\left( z_{jc}/T \right)}{\sum_{c'}\exp\left( z_{jc'}/T \right)}, \tag{3}\]

where \(z_{jc}\) are the log probabilities of the classifier and \(T\)
is fitted by minimizing the validation log-loss.

Furthermore, if we assume that heats are conditionally independent, the
probability mass function (\emph{pmf}) of the final match margin \(M\)
can be calculated by convolving the individual heat \emph{pmf}'s. After
observing \(k\) heats with an accumulated home margin \(s_{k}\), the
distribution over the remaining heats is convolved and shifted by the
current score:

\[P(M = m \mid k) = \left( \delta_{s_{k}} * p_{k + 1} * \ldots * p_{15} \right)(m). \tag{4}\]

The final score probabilities are determined directly from the
accumulated \emph{pmf}, according to:

\[P(\text{home}) = \sum_{m > 0}P(M = m), \quad P(\text{draw}) = P(M = 0), \quad P(\text{away}) = \sum_{m < 0}P(M = m).\]

Because the overall margin is bounded within \([-60, +60]\), the
\emph{pmf} is evaluated on a fixed 151-point grid, reducing each
convolution with a 5-point heat \emph{pmf} to five shifted additions.
This allows for no more than \(15 \times 5 \times 151\) scalar
operations for a complete update. This takes under 1 ms on a single CPU
core with NumPy and therefore allows for real-time forecast refreshes
after every heat.

Typical match conditions like track preparations, local weather, and
team performance on the day can produce positive correlation between
heat results within the same meeting. To capture this intra-match
dependence, we introduce a latent match-level random shift \(\mu\):

\[m_{j} = E\left[ m_{j} \right] + \mu + \varepsilon_{j},\qquad \mu \sim N\left( 0,\sigma_{\mu}^{2} \right), \tag{5}\]

where \(\varepsilon_{j}\) has the heat model variance \(v_{j}\).
Approximating \(\varepsilon_{j}\) as Gaussian, the posterior of \(\mu\)
after observing \(k\) heats with residuals
\(e_{j} = m_{j} - E\left[ m_{j} \right]\) is Gaussian with precision
\(\lambda_{k}\) and mean \({\hat{\mu}}_{k}\):

\[\lambda_{k} = \sigma_{\mu}^{-2} + \sum_{j \leq k}v_{j}^{-1},\qquad {\hat{\mu}}_{k} = \lambda_{k}^{-1}\sum_{j \leq k}e_{j}v_{j}^{-1}. \tag{6}\]

Each of the \(n_{r} = 15 - k\) remaining heats is shifted by the same
\(\mu\), so their sum incorporates an additional Gaussian term with mean
\(n_{r}{\hat{\mu}}_{k}\) and variance \(n_{r}^{2}/\lambda_{k}\).

The remaining heat \emph{pmf} from Eq. (4) is then convolved with this
Gaussian shift and discretized over the margin grid.

Because the total match margin is the sum of 15 heat differences, its
total variance exceeds the sum of individual heat variances by exactly
\(15^{2}\sigma_{\mu}^{2}\), which is the extra variance contribution
before the match. This yields the estimate of method-of-moments as:

\[{\hat{\sigma}}_{\mu}^{2} = \frac{1}{15^{2}}\left( \overline{S^{2}} - \overline{V} \right), \tag{7}\]

where \(S\) is the sum of heat residuals and \(V\) is the sum of
predicted heat variances in a match, both averaged over all training
matches (\(\overline{S^{2}}\) and \(\overline{V}\)). To prevent data
leakage, this estimator uses only test set residuals obtained through
leave-one-season-out validation, and earlier seasons only in the rolling
design.

In this study we compare the pre-match forecasts against three
baselines: empirical outcome frequencies estimated from the training
data, multinomial logistic regression using the difference in mean team
ratings, and Gaussian regression predicting the final match margin from
team ratings. For in-play evaluation at each step \(k\), a separate
multinomial logistic regression model is fitted at each step \(k\),
using the current margin and team rating difference as predictors. The
forecast quality is calculated with three class log-loss, the Brier
score \citep{brier1950}, and the Ranked Probability Score (RPS)
\citep{epstein1969, constantinou2012}:

\[\text{RPS} = \frac{1}{2}\sum_{r = 1}^{2}\left( \sum_{i \leq r}\left( P_{i} - Y_{i} \right) \right)^{2}, \tag{8}\]

where outcomes are ordered as home win, draw, and away win.

Given limitations of the RPS applied to match outcome probabilities
\citep{wheatcroft2021}, we treat log-loss as the primary evaluation
metric. Full margin distributions are evaluated using the continuous
ranked probability score (CRPS) \citep{gneiting2007} together with the
empirical coverage of the central 50\% and 80\% prediction intervals.
Statistical significance of performance differences is tested with a
paired bootstrap over matches using 5,000 resamples \citep{efron1993}.

\hypertarget{results}{%
\section{Results}\label{results}}

In this section, we look at how the compositional model performs across
both pre-match and in-play scenarios and compare it against baseline
methods on out-of-sample data. At first, we evaluate the overall
accuracy and calibration on final match results. In the next step,
continuous margin distributions are assessed and the evolution of the
forecasts as the heats progress is tracked. In Table 2 the heat models
are compared. Experiments were performed on 2055 test heats. From the
table we can notice that both classifiers clearly improve on class
frequencies, with LR slightly ahead of XGB at heat level. It can also be
noted that fitted temperatures were close to 1 and therefore we can
assume that the raw models were already nearly calibrated. Looking at
Figure 1, we can see that the frequencies follow the predicted
probabilities across the whole range with a per class calibration error
of 0.011. This also confirms the calibration observations. In addition,
the largest class level deviations are slightly under 3:3 prediction,
with mean prediction of 33.0\% against 35.8\% observed and over
prediction of 2:4, with prediction of 15.7\% against 12.8\%.

The last two rows of Table 2 also show the predictive value of rider
nominations. For heats 14 and 15 competitors are replaced by each team's
two highest rated riders. As can be noticed, for all heats, the proxy
increases the log-loss only moderately to 1.495 for LR and 1.491 for
XGB. To test the predictive value of these nominations, we ran an
additional experiment on the test seasons (2024--2025) by evaluating
heats 14 and 15 twice. At first, we use the top 2 proxy riders, and then
with the riders actually nominated. Because these two heats bring
together each team's best riders, they are naturally more competitive
and harder to forecast than standard heats. Also, their log-loss is
higher than the all-heat values in Table 2. Taking into consideration
only these two heats, the obtained log-loss is 1.576 with the proxies
and 1.561 with the nominated riders. The heat level gain is small
because teams usually nominate their two best performing riders.
Contrary, at match level this effect is more visible and with heats 1 to
13 fixed at their actual results and using the nominated riders rather
than top 2 proxies reduces match log-loss from 0.181 to 0.160.

\begin{longtable}[]{@{}lccc@{}}
\caption{Heat models, tested on seasons 2024 and 2025, for a total of
2055 heats. LR: multinomial logistic regression, XGB: gradient-boosted
trees, Acc.: accuracy, ECE: expected calibration error.}\tabularnewline
\toprule\noalign{}
Heat model & Log-loss & Acc. & ECE \\
\midrule\noalign{}
\endfirsthead
\toprule\noalign{}
Heat model & Log-loss & Acc. & ECE \\
\midrule\noalign{}
\endhead
\bottomrule\noalign{}
\endlastfoot
Class frequencies & 1.522 & 0.358 & \\
LR, actual riders & 1.430 & 0.381 & 0.012 \\
XGB, actual riders & 1.444 & 0.382 & 0.028 \\
LR, top 2 proxy for heats 14-15 & 1.495 & 0.358 & 0.024 \\
XGB, top 2 proxy for heats 14-15 & 1.491 & 0.355 & 0.012 \\
\end{longtable}

\begin{figure}
\centering
\includegraphics[width=3.4in,height=\textheight]{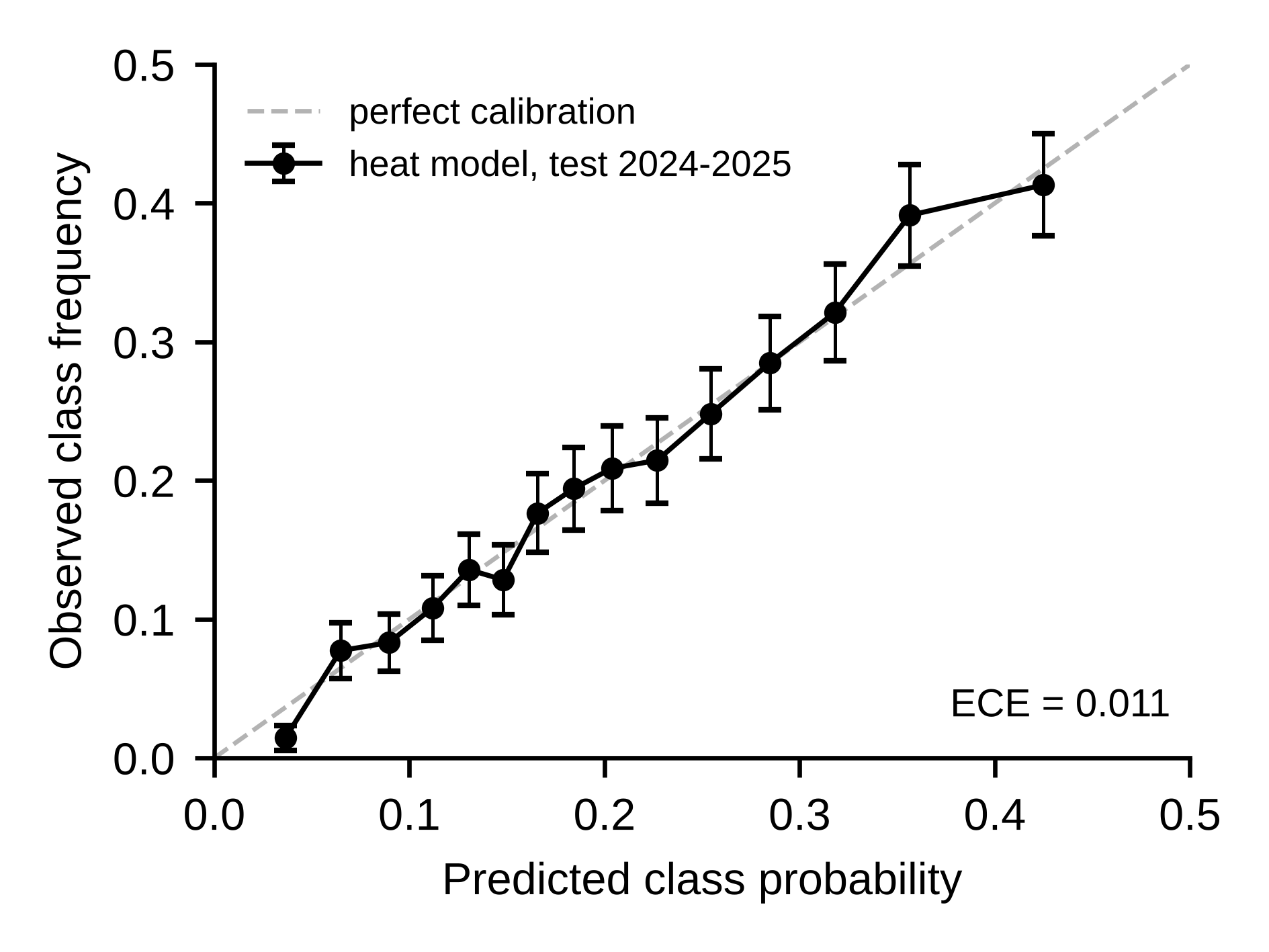}
\caption{Reliability of the calibrated heat model for XGB, with 95\%
intervals.}
\end{figure}

Moving from heat level accuracy, we now turn to pre-match predictions of
overall match results. In Table 3 we gathered the results of model
evaluation on a single, hold-out test that was kept untouched during
model training and validation. Composition achieves the lowest log-loss,
Brier score, and RPS on 137 tested matches. Interestingly, the XGB heat
predictions are slightly better than LR predictions even though their
standalone heat-level log-loss is higher. Still, the paired bootstrap
confidence interval of the log-loss gain over the team rating model is
not statistically significant and equal to -0.019. The 95\% confidence
interval, estimated with a paired bootstrap, included zero (−0.041 to
0.003). For the test performed season by season on all seasons, both
approaches performed nearly the same with the 3-class log-loss scores of
0.672 and 0.667 respectively, and 95\% confidence interval between
-0.013 and 0.024. Overall, before the match, compositional forecasting
matches the accuracy of a better team level baseline rather than
outperforming it.

\begin{longtable}[]{@{}lcccc@{}}
\caption{Pre-match results forecasts for test seasons 2024 \& 2025. RPS:
ranked probability score, Acc.: accuracy.}\tabularnewline
\toprule\noalign{}
Model & Log-loss & Brier & RPS & Acc. \\
\midrule\noalign{}
\endfirsthead
\toprule\noalign{}
Model & Log-loss & Brier & RPS & Acc. \\
\midrule\noalign{}
\endhead
\bottomrule\noalign{}
\endlastfoot
Class frequencies & 0.710 & 0.431 & 0.201 & 0.708 \\
Team Elo, LR & 0.547 & 0.316 & 0.144 & 0.752 \\
Team Elo, Gaussian margin & 0.547 & 0.320 & 0.146 & 0.759 \\
Composition, LR heats & 0.533 & 0.312 & 0.142 & 0.759 \\
Composition, XGB heats & 0.529 & 0.307 & 0.139 & 0.752 \\
Composition + latent & 0.541 & 0.314 & 0.143 & 0.752 \\
\end{longtable}

\begin{longtable}[]{@{}cccc@{}}
\caption{In-play log-loss after \emph{k} heats, rolling
evaluation.}\tabularnewline
\toprule\noalign{}
\emph{k} & Composition & + latent & Score + Elo LR \\
\midrule\noalign{}
\endfirsthead
\toprule\noalign{}
\emph{k} & Composition & + latent & Score + Elo LR \\
\midrule\noalign{}
\endhead
\bottomrule\noalign{}
\endlastfoot
0 & 0.672 & 0.685 & 0.667 \\
3 & 0.601 & 0.613 & 0.612 \\
6 & 0.526 & 0.539 & 0.539 \\
9 & 0.438 & 0.453 & 0.455 \\
12 & 0.354 & 0.369 & 0.363 \\
13 & 0.269 & 0.282 & 0.295 \\
14 & 0.196 & 0.198 & 0.218 \\
\end{longtable}

\begin{figure}
\centering
\includegraphics[width=3.4in,height=\textheight]{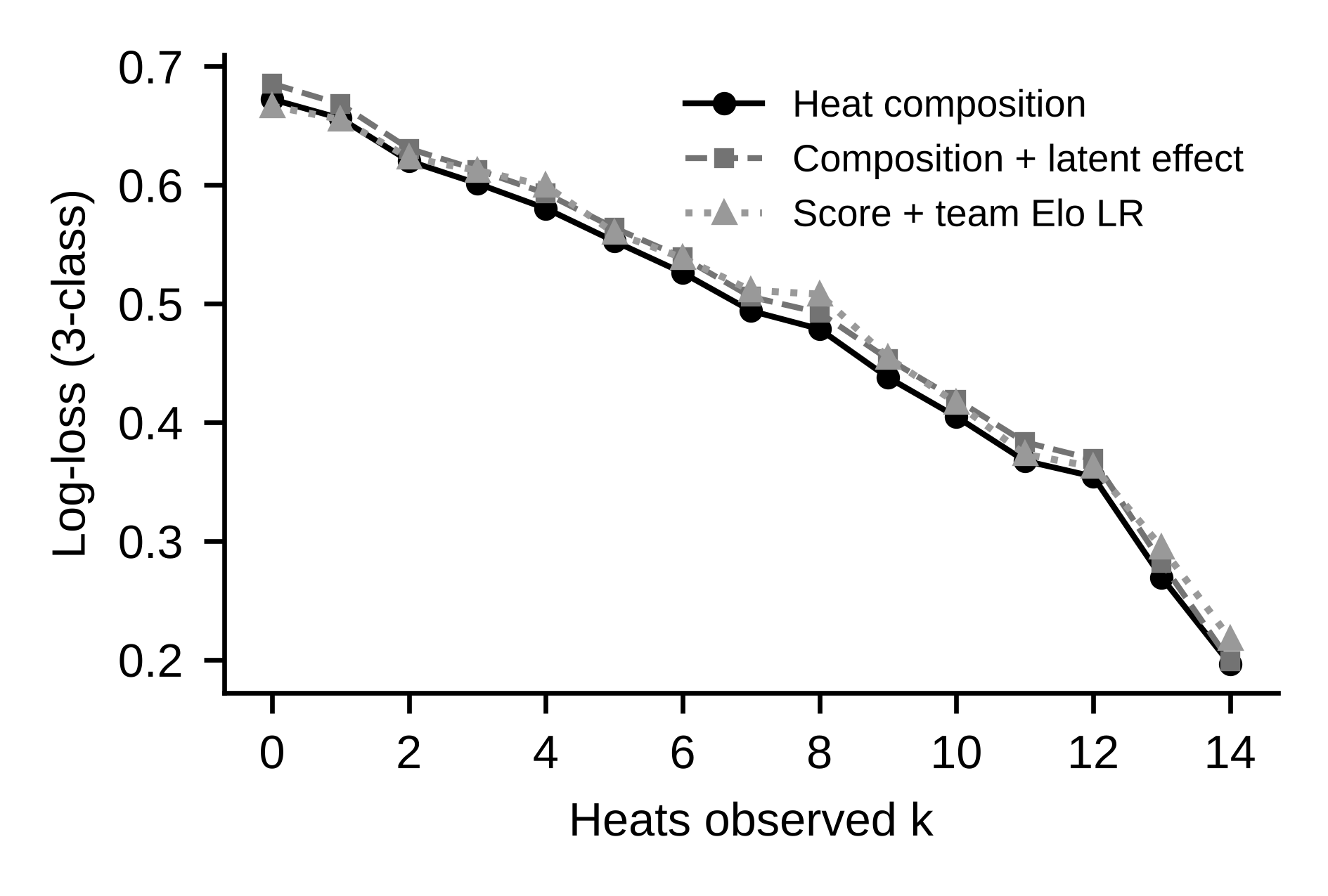}
\caption{In-play log-loss versus number of observed heats, rolling
evaluation.}
\end{figure}

Going from pre-match forecasts to live score updates, we used the same
rolling evaluation as before, where the model is retrained and assessed
step by step across multiple seasons rather than on a single fixed
dataset. Each time only data from prior seasons was used for training.
Results of that evaluation are reported in Table 4 and Figure 2. From
the 3\textsuperscript{rd} heat onward, the compositional model
outperforms the logistic regression baseline at every \emph{k}. As can
be seen from the table, the average log-loss improvement for heats
\emph{k} = 1-6 is -0.009 with 95\% CI from -0.026 to 0.008, -0.015 for
heats \emph{k} = 7-12 (95\% CI: -0.030 to 0.000) and reaches -0.024 for
heats 13 and 14 (95\% CI: -0.039 to -0.009). The largest improvement
occurs when the rider nominations for heats 14 and 15 are known. The
proposed heat model incorporates the nominated lineups directly, whereas
the logistic regression baseline cannot and uses only the current match
margin and the team rating difference. The static hold-out test shows
the same ranking at every \emph{k}, achieving a log-loss after heat 13
of 0.160 for a compositional model and 0.189 for the regression baseline
model.

To assess whether the overall in-play advantage of the compositional
model over the logistic regression baseline was consistent across
seasons, we compared the models' log-loss scores separately for each
season. The results are presented in Table 5. From the table, we can
note that for the in-play scenario, the compositional model achieved
lower log-loss in six of nine seasons and is worse by no more than 0.008
in the remaining three (seasons 2020-2022). In pre-match forecasting
neither model consistently leads, which is consistent with their overall
equivalence. Log-loss also varies across seasons. In 2017, the mean
rating difference of 58 Elo points between opponents was smallest with
highest log-loss. In 2025, the mean gap of 87 Elo points was one of the
largest and log-loss the lowest.

\begin{longtable}[]{@{}cccccc@{}}
\caption{Mean log-loss by season under rolling in-play evaluation.
\emph{n}: number of matches, comp.: composition.}\tabularnewline
\toprule\noalign{}
Year & \emph{n} & Pre: comp. & Pre: LR & In-play: comp. & In-play: LR \\
\midrule\noalign{}
\endfirsthead
\toprule\noalign{}
Year & \emph{n} & Pre: comp. & Pre: LR & In-play: comp. & In-play: LR \\
\midrule\noalign{}
\endhead
\bottomrule\noalign{}
\endlastfoot
2017 & 61 & 0.867 & 0.907 & 0.710 & 0.770 \\
2018 & 64 & 0.670 & 0.650 & 0.494 & 0.517 \\
2019 & 64 & 0.637 & 0.649 & 0.458 & 0.477 \\
2020 & 61 & 0.688 & 0.641 & 0.444 & 0.438 \\
2021 & 63 & 0.799 & 0.756 & 0.489 & 0.485 \\
2022 & 69 & 0.679 & 0.662 & 0.493 & 0.485 \\
2023 & 68 & 0.634 & 0.668 & 0.447 & 0.461 \\
2024 & 68 & 0.592 & 0.587 & 0.383 & 0.406 \\
2025 & 69 & 0.515 & 0.507 & 0.313 & 0.315 \\
\end{longtable}

Having examined the accuracy of win, draw, and loss forecasting across
seasons, we next assess how well compositional model captures
uncertainty in the final match margin, see Figure 3. Assuming heat
independence, the prediction intervals are too narrow. The observed
variance of the margin forecast errors is 1.41 times the predicted
variance on the frozen test and 1.62 times the predicted variance for
the leave-one-season-out training errors. On the frozen test, the
nominal 80\% prediction interval covers only 73\% of matches, see Table
6. With first order residual autocorrelation of only 0.015, the excess
variance reflects small positive correlations distributed across the
entire meeting. This means that an average pairwise correlation of about
0.03 across the 15 heats would be sufficient to produce a variance ratio
of roughly 1.4 if the heat variances were similar. Equation (5) captures
this type of dependence through a shared match-level effect, with an
estimated standard deviation \(\sigma_{\mu}\) of 0.47 points per heat on
the frozen-test fit and 0.20-0.40 points across the season-by-season
fits. Adding \(\mu\) restores the coverage bringing it closer to the
nominal 80\%. The coverage rises from 73\% to 82\% on the frozen test
and from 76\% to 80\% in the season-by-season evaluation. It also
reduces the continuous ranked probability score (CRPS) to the level of
the Gaussian margin regression. The improvement in margin forecasts
comes at the cost of higher match result log-loss as seen in Table 4.
Integrating over \(\mu\) spreads probability mass towards larger
margins, which matters for intervals but not that much for win-draw-loss
probabilities, where the independent model is already precise enough.

\begin{figure}
\centering
\includegraphics[width=3.4in,height=\textheight]{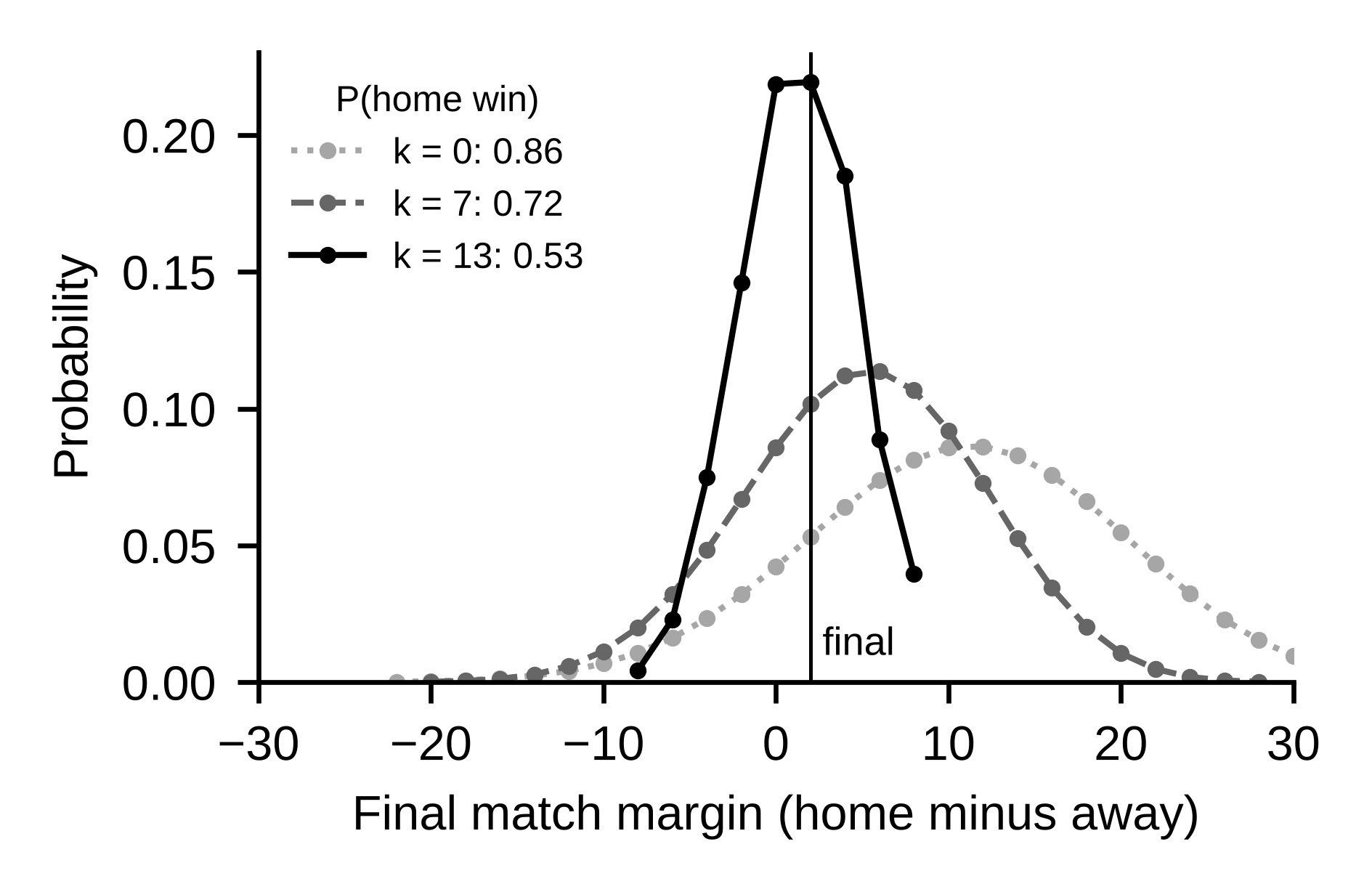}
\caption{Predicted final margin pmf for a 2024 test match: before the
match, after heat 7 and after heat 13.}
\end{figure}

\begin{longtable}[]{@{}lcccc@{}}
\caption{Pre-match margin distribution for 2024-2025 test set. CRPS:
continuous ranked probability score, MAE: mean absolute error, Cov.:
empirical coverage of the central prediction interval.}\tabularnewline
\toprule\noalign{}
Model & CRPS & MAE & Cov. 50\% & Cov. 80\% \\
\midrule\noalign{}
\endfirsthead
\toprule\noalign{}
Model & CRPS & MAE & Cov. 50\% & Cov. 80\% \\
\midrule\noalign{}
\endhead
\bottomrule\noalign{}
\endlastfoot
Gaussian margin regression & 6.16 & 8.73 & 0.52 & 0.80 \\
Composition & 6.23 & 8.86 & 0.49 & 0.73 \\
Composition + latent & 6.17 & 8.86 & 0.56 & 0.82 \\
\end{longtable}

\hypertarget{discussion}{%
\section{Discussion}\label{discussion}}

Compositional forecasting offers three practical advantages without
sacrificing the pre-match accuracy. First, in-play updating is exact,
computationally inexpensive, and requires no separate models for every
match heat. Here, one heat model is used to forecast points for all 15
heats, both pre-match and after each of 1--14 heats. The second
advantage is that the new information that arrives during the match,
like rider substitutions and nominations for the final two heats is
seamlessly incorporated through the heat model. The value of this is
reflected in the larger accuracy gains observed after heat 13. The third
is that a full margin distribution is available for example for the
probability of a bonus point in the two-leg aggregate which depends on
the margin and not only on the winner.

The comparison with tennis illustrates why composition adds value across
different sports. In tennis, composition is valuable mainly because the
scoring rules are non-linear. The nonlinear scoring rules can amplify
small changes in point probabilities into large changes in match
probabilities. In speedway, match aggregation is a simple addition and
before the match results suggest that a team-level model already
captures much of the available predictive information. The advantage of
the compositional forecasting becomes clearer during the match, where
the exact rider pairings and starting gates of the remaining heats are
known.

The main limitation of the baseline compositional framework is the heat
independence assumption. While the latent match effect formulated in
Equations (5)-(7) provides a simple correction, it restores prediction
interval coverage at cost of categorical results log-loss. Moreover,
allowing the latent shift to vary by heat or by team could help balance
the prediction interval coverage and result log-loss trade-off. Another
extension would be to allow \emph{μ} to include tactical reserves, when
a team that loses by six or more points can substitute a stronger rider.
This rule is not modeled here and is one reason for the remaining
dependence. Furthermore, integrating additional information like
starting gate bias \citep{williamson2020} and rider reaction times
\citep{markowski2023} could improve the heat model itself.

\hypertarget{conclusion}{%
\section{Conclusion}\label{conclusion}}

Combining a heat-level classifier with discrete convolution provides a
unified probabilistic model for both the outcome and the final margin of
a speedway match. Before the match, this model equals the team rating
and improves in-play forecasts significantly once the final heats
lineups are nominated. It also provides margin distributions whose
calibration is restored with a closed-form latent match effect.
Moreover, it is worth to notice that each forecast update takes less
than a millisecond making the approach suitable for live forecasting.
More broadly, this compositional framework naturally generalizes and can
be applied to any forecast domain where an aggregate result is the sum
of individual predictable subevents.

  \bibliography{arxiv.bib}

\end{document}